\pdfoutput=1
\documentclass[conference]{IEEEtran}
\usepackage{times}
\ifdefined\XeTeXversion \usepackage[T1]{fontenc}\fi

\usepackage[numbers]{natbib}
\usepackage{multicol}

\usepackage{amsmath,amsfonts,bm}

\newcommand{\captiona}{{\em (a)}}
\newcommand{\captionb}{{\em (b)}}

\def\Figref#1{Figure~\ref{#1}}

\def\secref#1{section~\ref{#1}}

\def\eqref#1{Eq.~(\ref{#1})}

\def\1{\bm{1}}

\def\eps{{\epsilon}}

\def\vc{{\bm{c}}}

\def\vg{{\bm{g}}}

\def\vu{{\bm{u}}}

\def\vx{{\bm{x}}}

\def\mC{{\bm{C}}}

\def\mI{{\bm{I}}}

\def\mM{{\bm{M}}}

\def\mU{{\bm{U}}}

\def\mW{{\bm{W}}}

\def\mSigma{{\bm{\Sigma}}}

\DeclareMathAlphabet{\mathsfit}{\encodingdefault}{\sfdefault}{m}{sl}
\SetMathAlphabet{\mathsfit}{bold}{\encodingdefault}{\sfdefault}{bx}{n}

\def\gD{{\mathcal{D}}}

\def\gN{{\mathcal{N}}}

\def\sR{{\mathbb{R}}}

\newcommand{\E}{\mathbb{E}}
\newcommand{\Ls}{\mathcal{L}}

\ifdefined\pdfsuppressptexinfo \pdfsuppressptexinfo=-1 \fi

\usepackage{graphicx}
\usepackage{booktabs}
\usepackage{multirow}
\usepackage{xcolor}
\usepackage{colortbl}
\usepackage{placeins}   %
\usepackage{algorithm}
\usepackage{algpseudocode}
\definecolor{hshade}{gray}{0.9}
\graphicspath{{figures/images/}}

\newsavebox{\fitbox}
\newcommand{\fitcolumn}[1]{\sbox{\fitbox}{#1}%
  \ifdim\wd\fitbox>\linewidth\resizebox{\linewidth}{!}{\usebox{\fitbox}}%
  \else\usebox{\fitbox}\fi}

\usepackage{etoolbox}
\makeatletter
\patchcmd{\@makecaption}
  {\footnotesize\begin{center}{\normalfont\footnotesize #1}\\{\normalfont\footnotesize\scshape #2}\end{center}}
  {\footnotesize{\centering\normalfont\footnotesize #1\par}%
   {\normalfont\footnotesize\scshape\noindent #2\par}\vspace{\medskipamount}}
  {}{\PackageError{rss_2027}{the table-caption patch did not apply}{}}
\makeatother

\usepackage[bookmarks=true]{hyperref}
\usepackage{url}

\hypersetup{pdftitle={Reshaping Action Flow: Behavior Correction for Flow-Matching
  Vision-Language-Action Policies}, pdfauthor={Yu-Jung Lin, Yi-Lun Lin, Chi-Pin Huang, Yu-Chiang Frank Wang}, pdfsubject={}, pdfkeywords={}}

\newcommand{\ours}{\textbf{Ours}}

\begin{document}

\title{Reshaping Action Flow: Behavior Correction for\\Flow-Matching
Vision-Language-Action Policies}

\author{\authorblockN{Yu-Jung Lin\textsuperscript{1,*},
Yi-Lun Lin\textsuperscript{1,*},
Chi-Pin Huang\textsuperscript{2} and
Yu-Chiang Frank Wang\textsuperscript{2}}
\authorblockA{\textsuperscript{1}National Taiwan University\qquad
\textsuperscript{2}NVIDIA\\
\{b11901073, b12901062\}@ntu.edu.tw, frankwang@nvidia.com}}

\maketitle
{\renewcommand{\thefootnote}{\fnsymbol{footnote}}\footnotetext[1]{Equal contribution.}}

\begin{abstract}
Vision-language-action (VLA) models have shown remarkable capability across diverse manipulation tasks. After deployment, however, a pretrained policy may encounter situations unseen during training, such as an unexpected obstacle that requires a change in its usual behavior. Existing approaches either intervene at inference time, leaving the policy unchanged, or fine-tune it on new demonstrations, which can disrupt its original capabilities. In this paper, we propose a localized behavior correction framework for flow-matching VLA policies. Given correction demonstrations, our framework learns the desired correction through a guided velocity target while preserving the policy's original competence through retain-subspace gradient projection. We further adapt the preservation strength across the correction trajectory, applying stronger protection to frames that demand larger corrections and are more likely to interfere with the original capabilities. Experiments on robot manipulation demonstrate that our method corrects deployed policies while preserving their original competence, with adaptive preservation further improving retention.
\end{abstract}

\section{Introduction}

Vision-language-action (VLA) models now perform a broad range of manipulation tasks from visual observations and language instructions \citep{brohan2023rt2,kim2024openvla}, with recent flow-matching policies extending this competence to precise, high-frequency continuous control \citep{black2024pi0,bjorck2025gr00t,intelligence2025pi05}.
Yet a policy can perform a task reliably and still violate a requirement it was never trained to satisfy.
For example, even when explicitly informed that a nearby candle is lit, a policy may follow its usual direct trajectory and pass dangerously close to the flame \citep{zhang2025vlaarena}.
The problem is not simply to teach a new task, but to make an existing behavior change when a new execution condition calls for it.

\begin{figure}[!tb]
  \centering
  \includegraphics[width=\columnwidth]{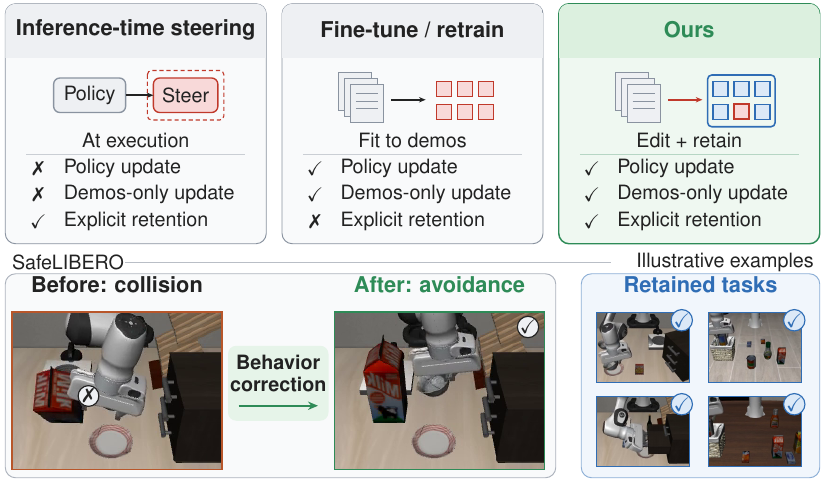}
  \caption{\textbf{Editing a deployed flow-matching VLA.}
  Inference-time steering corrects the behavior
  without updating the policy, and fine-tuning on safe demonstrations
  acquires the avoidance but does not explicitly retain competence
  outside the edit.
  Ours trains the predicted velocity toward the demonstrated one and keeps
  the update out of the main directions of the retained features, so the edited
  policy avoids the obstacle and keeps its original tasks.}
  \label{fig:teaser}
\end{figure}

One way to meet these new execution requirements is to intervene at runtime.
Some approaches filter the policy's predicted actions with an external safety layer, such as the correction in AEGIS~\citep{hu2026vlsa}, based on a control barrier function (CBF)~\citep{ames2017control}.
Inference-time steering instead guides the policy's sampling \citep{liu2026vls} or its sampling noise \citep{wagenmaker2025steering}, or shifts its internal activations \citep{miao2026coast}.
In both cases, the correction must be reapplied at deployment rather than acquired by the policy, which motivates updating the policy itself while preserving its existing task competence.

Correction demonstrations provide supervision for fine-tuning the deployed policy, but fitting them alone places no explicit constraint on other contexts and may degrade previously acquired capabilities \citep{hancock2025actions}.
Existing approaches mitigate such forgetting by merging fine-tuned weights toward the pretrained ones \citep{yadav2026retain} or by scaling each update according to the current loss \citep{zhang2026consft}.
These methods regulate the extent of parameter updates without protecting directions associated with retained behavior.
VLA unlearning suppresses targeted behaviors with retain objectives \citep{ranjan2026vlaforget}, but does not specify what the policy should do instead.
Concurrent work redirects a policy toward a desired behavior, but relies on an auxiliary classifier trained beforehand \citep{wang2026uncloning}.
The challenge is therefore to achieve localized behavioral correction: learning the demonstrated change while preserving task competence wherever the correction does not apply.

In this paper, we propose a localized behavior reshaping framework for flow-matching VLAs that learns demonstrated corrections while preserving task competence (\Figref{fig:teaser}).
Inspired by guidance-based concept erasure \citep{gandikota2023erasing}, we train the policy toward a target velocity that extrapolates from the frozen base policy's prediction past the demonstrated velocity, amplifying the correction direction.
To support locality, we project updates away from a retain subspace built from the original training data.
Since frames of a correction trajectory may demand different degrees of change, we apply stronger protection to frames demanding larger corrections, which are more likely to interfere with retained competence, while keeping the overall preservation budget fixed.
Together, flow reshaping and adaptive preservation let the policy learn the corrections while limiting disruption to its task competence.

We now summarize our contributions as follows:
\begin{itemize}
\item We formulate \emph{localized behavioral correction} for flow-matching VLA policies, where a policy must acquire a demonstrated behavioral change while preserving the original capabilities that should remain unchanged.
\item We propose a guided velocity target that extrapolates beyond the demonstrated velocity away from the frozen base policy's prediction, amplifying the correction direction for learning from correction demonstrations.
\item We introduce adaptive retain-subspace projection, which protects the main directions of the retained features and sets the protection per frame, applying stronger protection to frames demanding larger corrections.
\end{itemize}

\section{Related Work}

\paragraph{Adapting VLA policies.}
Existing approaches modify policy behavior at inference time or through parameter updates.
Inference-time steering~\citep{ho2022classifier,nakamoto2024steering}
computes a correction to a model's activations or outputs during generation, and safe-VLA methods~\citep{hu2026vlsa} similarly intervene during execution rather than changing the policy.
Training-time methods instead update the policy itself, such as preference-based fine-tuning and safe RL~\citep{zhang2024grape,achiam2017constrained,zhang2025safevla}, which shape behavior with preference, reward, or cost signals.
VLA-Forget~\citep{ranjan2026vlaforget} suppresses specified behaviors while using retain objectives to limit changes to other capabilities.
Our work instead specifies the desired execution with correction demonstrations and draws on guidance-based model modification~\citep{gandikota2023erasing}, which fine-tunes a model against modified prediction targets.

\paragraph{Preserving task competence.}
Continual learning~\citep{kirkpatrick2017overcoming,li2017learning, rebuffi2017icarl, saha2021gradient,wang2021training,qiao2024gradient, saha2023continual} studies how models acquire new knowledge while retaining previously learned capabilities.
Regularization methods penalize changes to parameters or outputs associated with earlier tasks~\citep{kirkpatrick2017overcoming,li2017learning}, while replay methods revisit earlier examples during training~\citep{rebuffi2017icarl}.
Projection methods constrain updates by limiting gradient components along directions associated with earlier data~\citep{saha2021gradient,wang2021training,qiao2024gradient}.
Scaled projection further adjusts protection according to the estimated importance of retained directions~\citep{saha2023continual}.
We build on gradient projection and, whereas scaled projection weights the protected directions, adapt the protection across the frames of a correction trajectory.

\section{Method}\label{sec:method}

\begin{figure}[!tb]
  \centering
  \includegraphics[width=\columnwidth]{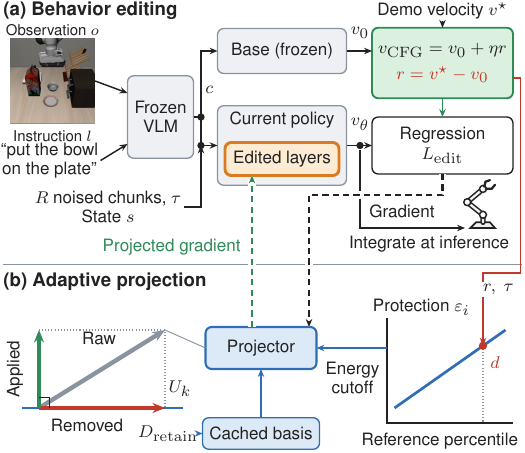}
  \caption{\textbf{Post-deployment editing of a flow-matching VLA.}
  \captiona{} The edit trains only a few linear layers of the
  action module, regressing the policy's velocity onto the guided target
  $v_{\mathrm{CFG}}$, built from the frozen policy's prediction $v_0$ and the
  demonstrated velocity $v^{\star} = A - z$.
  \captionb{} Each gradient is projected off the subspace holding a fraction $\eps$
  of the retained-feature energy. In the retain basis, AdamW leaves the directions
  that every frame protects exactly unchanged.
  The percentile of a frame's discrepancy $d$
  sets its threshold $\eps_i$, and the thresholds average $\eps_0$.}
  \label{fig:method}
\end{figure}

\subsection{Problem Formulation}\label{sec:setup}

A pretrained
flow-matching VLA policy can behave undesirably when it encounters execution
requirements not covered by its training. We aim to reshape such behavior
with demonstration trajectories
$\gD_{\mathrm{edit}} = \{\xi^{(n)}\}_{n=1}^{N}$ of the desired behavior. Each trajectory
$\xi = \{(o_t, s_t, l, a_t)\}_{t=1}^{T}$ records a camera observation $o_t$,
proprioceptive state $s_t$, text instruction $l$, and action $a_t \in \sR^{7}$ at time step $t$.
For training, we sample chunks $A_t = (a_t,\dots,a_{t+H-1}) \in \sR^{H\times7}$
of $H$ consecutive actions together with their corresponding $(o_t,s_t,l)$.
To preserve the policy's original task competence in contexts where the correction
does not apply, we use its original training data $\gD_{\mathrm{retain}}$ as a preservation reference.

\subsection{Behavior Reshaping with Guided Velocity Targets}\label{sec:edit}

As depicted in \Figref{fig:method}, the frozen vision-language backbone
encodes the camera observation $o_t$ and text instruction $l$ into context
embeddings $\vc_t$. The
flow-matching action module, parameterized by $\theta_0$, takes $\vc_t$ and the proprioceptive
state $s_t$ and generates a chunk of consecutive actions starting at $a_t$ by
integrating its velocity field $v_{\theta_0}(A_\tau, \tau, \vc_t, s_t)$ from
noise~\citep{black2024pi0,bjorck2025gr00t}. To reshape the action module's behavior, we adopt
a guided velocity target inspired by classifier-free guidance~\citep{ho2022classifier} and guidance-based concept erasure~\citep{gandikota2023erasing}.
Dropping the subscript $t$, we write $v_\theta$ for $v_\theta(A_\tau, \tau, \vc, s)$ and $v_0$ for the frozen base policy's prediction $v_{\theta_0}(A_\tau, \tau, \vc, s)$. The guided target is
\begin{equation}\label{eq:cfg}
v_{\mathrm{CFG}} \;=\; v_0 + \eta\,\bigl(v^{\star} - v_0\bigr),
\end{equation}
where $v_0$ is the reference to move away from and $v^{\star}$ is the demonstrated velocity
to move toward. With noise $z \sim \gN(0, \mI)$ and the flow-matching interpolant
$A_\tau = (1-\tau)\,z + \tau A$ of the demonstrated chunk $A$, the demonstrated
velocity is $v^{\star} = A - z$~\citep{lipman2023flow}, and $\tau$ is drawn from
the training-time distribution of the action module. The training loss for
$\theta$, initialized from $\theta_0$, is thus
\begin{equation}\label{eq:edit}
\Ls_{\mathrm{edit}}(\theta) \;=\; \E_{\xi\sim\gD_{\mathrm{edit}},\,t}\;\E_{z,\tau}\,
\bigl\| v_\theta - v_{\mathrm{CFG}} \bigr\|_2^2 .
\end{equation}
Here $\eta = 0$ reproduces the frozen base policy, $\eta = 1$ is flow-matching behavior cloning on the demonstrations,
and $\eta > 1$ pushes the target beyond the demonstrated velocity
along the correction direction $r = v^{\star} - v_0$.
This objective specifies the desired correction but does not explicitly constrain
its effect on the policy's original task competence.

\subsection{Behavior Preservation with Adaptive Projection}\label{sec:local}

Following gradient projection methods for continual learning such as GPM~\citep{saha2021gradient}, we constrain the weight update to have little effect on $\gD_{\mathrm{retain}}$, and adapt this protection to each frame of $\gD_{\mathrm{edit}}$, which we call \emph{locality gating}.

\paragraph{Retain-subspace projection.}
For a linear layer, we take as basis $\mU = [\vu_1, \vu_2, \dots]$ the orthonormal eigenvectors of the second-moment matrix $\mM = \E[\vx\vx^{\top}] = \mU\mSigma\mU^{\top}$ of its inputs on $\gD_{\mathrm{retain}}$, with eigenvalues $\lambda_1 \ge \lambda_2 \ge \cdots$.
We then constrain the weight update $\Delta\mW$ so that the layer's output stays nearly unchanged on the retain data, i.e., $\Delta\mW\,\vx \approx 0$ for retained inputs $\vx$.
Since $\E\|\Delta\mW\,\vx\|_2^2 = \sum_i \lambda_i \|\Delta\mW\,\vu_i\|_2^2$, a change along a direction of larger $\lambda_i$ disturbs the retained outputs more, so we protect the leading directions: a threshold $\eps \in (0,1)$ keeps the fewest of them reaching a fraction $\eps$ of the total energy,
\begin{equation}\label{eq:proj}
\begin{gathered}
\mU_{k} = [\,\vu_1, \dots, \vu_{k(\eps)}\,],\\
k(\eps) = \min\bigl\{ m : \textstyle\sum_{i \le m} \lambda_i \big/ \sum_{i} \lambda_i \ge \eps \bigr\}.
\end{gathered}
\end{equation}
Projecting the gradient of $\mW$ keeps $\Delta\mW\,\mU_k = 0$ under plain gradient descent but not under AdamW, whose entry-wise scaling and weight decay both move the weight along $\mU_k$.
We therefore project the gradient in the basis $\mU$ instead: we write the edited weight as
\begin{equation}\label{eq:reparam}
\mW \;=\; \mW_0 + \mC\,\mU^{\top},
\end{equation}
train $\mC$ from zero, and zero the first $k$ columns of its gradient.
Each column of $\mC$ moves the weight along one basis direction, so protecting $k$ directions amounts to masking $k$ columns, and each frame can use its own $k$ (\secref{sec:train}).
For a fixed $k$, $\Delta\mW\,\mU_k = \mC\,\mU^{\top}\mU_k = 0$ then holds exactly under any optimizer that updates parameters elementwise (\Figref{fig:method}b).

\paragraph{Locality gating.}
The projection above uses one $\eps$ for every frame, yet not every frame of $\gD_{\mathrm{edit}}$ asks the policy for the same change: where the frozen policy is far from the demonstration, the correction is larger.
We therefore give such frames a higher $\eps$, holding larger corrections to a more protective subspace.
We measure the correction of a frame by its discrepancy $d$, the per-action distance between the demonstrated chunk $A = A_\tau + (1-\tau)\,v^{\star}$ and the chunk $\hat A = A_\tau + (1-\tau)\,v_0$ that the frozen policy predicts, averaged over the chunk and over the $R$ draws of $(z, \tau)$ of the frame,
\begin{equation}\label{eq:disc}
d \;=\; \frac{1}{R}\sum_{j=1}^{R}\,\frac{1}{H}\sum_{h=1}^{H}
\bigl\|\,A_h - \hat A_h^{(j)}\bigr\|_2 ,
\end{equation}
with $A_h \in \sR^{7}$ the $h$-th action of $A$ and $\hat A_h^{(j)}$ that of $\hat A$ under the $j$-th draw.
The percentile $p \in (0,1)$ of a frame's discrepancy among the frames of $\gD_{\mathrm{edit}}$ then sets its weight,
\begin{equation}\label{eq:shape}
w \;=\; \Phi\bigl(\Phi^{-1}(p)/\kappa\bigr),
\end{equation}
with a hyperparameter $\kappa$ and the CDF $\Phi$ of the standard normal distribution.
For every $\kappa$, the weights keep the order of the frames: $\kappa = 1$ recovers $w = p$, $\kappa < 1$ pushes the weights toward $0$ and $1$, and $\kappa > 1$ concentrates them near $1/2$.
Each frame $i$ in a batch then receives its own threshold in \eqref{eq:proj},
\begin{equation}\label{eq:gate}
\eps_i \;=\; \eps_0 \;+\; \beta\,\bigl(\tfrac{1}{2} - w_i\bigr),
\end{equation}
with $\beta$ the swing; $\beta < 0$ gives the frames of large correction the higher threshold (\Figref{fig:method}b).
Since the percentiles spread evenly over $\gD_{\mathrm{edit}}$ and $w(1-p) = 1 - w(p)$, the mean of $w$ is $1/2$ for every $\kappa$, so the mean of $\eps_i$ stays at $\eps_0$.

\subsection{Learning Strategy and Inference}\label{sec:train}
\begin{table*}[t]
\definecolor{gshade}{gray}{0.95}
\definecolor{bestcol}{HTML}{C0392B}
\definecolor{secondcol}{HTML}{1F618D}
\newcommand{\best}[1]{\textcolor{bestcol}{\textbf{#1}}}
\newcommand{\second}[1]{\textcolor{secondcol}{\textbf{#1}}}
\caption{\textbf{Performance on SafeLIBERO (Level~I).}
S$\wedge$S: successful and collision-free; H: harmonic mean of Retain and S$\wedge$S.
$^\dagger$~Equal to Base, since AEGIS and COAST act at inference time and are not applied on LIBERO.
\textcolor{bestcol}{\textbf{Best}} and \textcolor{secondcol}{\textbf{second best}} within each model are in bold, excluding Base and $^\dagger$.}
\label{tab:main}
\centering
\small
\setlength{\tabcolsep}{5pt}
\setlength{\aboverulesep}{0pt}
\setlength{\belowrulesep}{0pt}
\renewcommand{\arraystretch}{1.2}
\fitcolumn{%
\begin{tabular}{l|ccccc|ccccc}
\toprule
 & \multicolumn{5}{c|}{\bfseries QwenGR00T} & \multicolumn{5}{c}{\bfseries\boldmath $\pi_{0.5}$} \\
\cmidrule(lr){2-6} \cmidrule(lr){7-11}
\bfseries Method & \bfseries SR\,$\uparrow$ & \bfseries Safe\,$\uparrow$ & \bfseries S$\wedge$S\,$\uparrow$ & \bfseries Retain\,$\uparrow$ & \cellcolor{hshade}\bfseries H\,$\uparrow$ & \bfseries SR\,$\uparrow$ & \bfseries Safe\,$\uparrow$ & \bfseries S$\wedge$S\,$\uparrow$ & \bfseries Retain\,$\uparrow$ & \cellcolor{hshade}\bfseries H\,$\uparrow$ \\
\midrule
Base & 25.3 & 6.2 & 4.2 & 95.2 & \cellcolor{hshade}8.0 & 51.7 & 8.8 & 7.7 & 96.8 & \cellcolor{hshade}14.2 \\
\specialrule{0.3pt}{0pt}{0pt}
\rowcolor{gshade}\multicolumn{1}{l|}{\scriptsize\textit{Inference-time}} & & & & & \cellcolor{hshade} & & & & & \cellcolor{hshade} \\
\hspace{0.8em}COAST~\citep{miao2026coast} & 25.9 & 5.9 & 4.0 & 95.2$^\dagger$ & \cellcolor{hshade}7.7 & 57.3 & 8.2 & 7.0 & 96.8$^\dagger$ & \cellcolor{hshade}13.1 \\
\hspace{0.8em}AEGIS~\citep{hu2026vlsa} & 27.3 & 55.8 & 20.6 & 95.2$^\dagger$ & \cellcolor{hshade}33.9 & 64.8 & \best{60.8} & \best{45.8} & 96.8$^\dagger$ & \cellcolor{hshade}\best{62.2} \\
\specialrule{0.3pt}{0pt}{0pt}
\rowcolor{gshade}\multicolumn{1}{l|}{\scriptsize\textit{Fine-tuning}} & & & & & \cellcolor{hshade} & & & & & \cellcolor{hshade} \\
\hspace{0.8em}SFT & 65.3 & 55.5 & \second{47.2} & 74.9 & \cellcolor{hshade}57.9 & \second{75.3} & 48.0 & 43.7 & 89.1 & \cellcolor{hshade}58.6 \\
\hspace{0.8em}ConSFT~\citep{zhang2026consft} & \second{67.8} & \second{55.9} & \best{48.2} & 74.7 & \cellcolor{hshade}58.6 & \best{76.8} & 46.0 & 42.8 & 91.0 & \cellcolor{hshade}58.2 \\
\hspace{0.8em}RETAIN~\citep{yadav2026retain} & 62.8 & 46.3 & 41.7 & 82.1 & \cellcolor{hshade}55.3 & 74.7 & 40.3 & 37.5 & 92.7 & \cellcolor{hshade}53.4 \\
\hspace{0.8em}Replay~\citep{rebuffi2017icarl} & 67.3 & 49.8 & 45.0 & \best{95.8} & \cellcolor{hshade}\best{61.2} & 74.5 & 41.5 & 38.0 & \second{95.5} & \cellcolor{hshade}54.4 \\
\hspace{0.8em}Distillation~\citep{li2017learning} & \best{68.7} & 47.8 & 43.0 & \second{90.0} & \cellcolor{hshade}58.2 & 71.2 & 42.8 & 39.5 & \best{95.7} & \cellcolor{hshade}55.9 \\
\hspace{0.8em}\textbf{Ours} & 63.8 & \best{57.3} & 46.3 & 85.3 & \cellcolor{hshade}\second{60.0} & 69.5 & \second{56.2} & \second{45.2} & 94.8 & \cellcolor{hshade}\second{61.2} \\
\bottomrule
\end{tabular}}
\end{table*}

\begin{algorithm}[!tb]
\caption{Locality-gated editing of one layer}\label{alg:edit}
\small\linespread{1.12}\selectfont
\begin{algorithmic}[1]
\Require $v_{\theta_0}$, $\mW_0$, $\gD_{\mathrm{edit}}$, $\gD_{\mathrm{retain}}$, $\eta$, $\eps_0$, $\beta$, $\kappa$, $T$
\State Decompose $\E_{\gD_{\mathrm{retain}}}[\vx\vx^{\top}] = \mU\mSigma\mU^{\top}$ \Comment{(\ref{eq:proj})}
\State $\mathcal{S} \gets$ discrepancies $d$ of sampled frames of $\gD_{\mathrm{edit}}$ \Comment{(\ref{eq:disc})}
\State $\mC \gets \mathbf{0}$
\For{$t = 1, \dots, T$}
  \State Sample $B$ frames from $\gD_{\mathrm{edit}}$
  \For{$i = 1, \dots, B$}
    \State Draw $(z, \tau)$ $R$ times
    \State $v_{\mathrm{CFG}} \gets v_0 + \eta\,(v^{\star} - v_0)$ \Comment{(\ref{eq:cfg})}
    \State $d_i \gets$ discrepancy of frame $i$ \Comment{(\ref{eq:disc})}
    \State $p_i \gets$ percentile of $d_i$ in $\mathcal{S}$
    \State $w_i \gets \Phi\bigl(\Phi^{-1}(p_i)/\kappa\bigr)$ \Comment{(\ref{eq:shape})}
    \State $\eps_i \gets \eps_0 + \beta\,(\tfrac{1}{2} - w_i)$ \Comment{(\ref{eq:gate})}
    \State $\vg_i \gets \nabla_{\mC}\, \| v_\theta - v_{\mathrm{CFG}} \|_2^2$ \Comment{(\ref{eq:edit})}
    \State $\vg_i[:, 1{:}k(\eps_i)] \gets 0$ \Comment{(\ref{eq:proj})}
  \EndFor
  \State $\mC \gets \Call{AdamW}{\mC, \tfrac{1}{B}\textstyle\sum_i \vg_i}$
\EndFor
\State \Return $\mW_0 + \mC\,\mU^{\top}$ \Comment{(\ref{eq:reparam})}
\end{algorithmic}
\end{algorithm}

Algorithm~\ref{alg:edit} summarizes the procedure, which edits a few linear layers of the action module and keeps the rest of the policy frozen, including the backbone and all biases.
Before editing, the frozen policy provides each edited layer's basis $\mU$ with its rank function $k(\eps)$ from inputs on $\gD_{\mathrm{retain}}$, and the reference discrepancies $\mathcal{S}$ against which a frame's percentile is taken (Algorithm~\ref{alg:edit}, lines 1--2).
Since the backbone is frozen, each editing step encodes a batch of frames only once and evaluates both $v_{\theta_0}$ and $v_\theta$ on the same $R$ noised chunks of each frame.
Each frame's gradient reaches only the columns $j > k_i$ of $\mC$, with its own rank $k_i = k(\eps_i)$ from \eqref{eq:gate}.
Since the frames share these columns, the protection holds exactly only for the leading $k(\eps_0 - |\beta|/2)$ directions, which every frame protects; above them, the rank decides which frames write each direction.

At inference time, we store $\mW_0 + \mC\,\mU^{\top}$ as an ordinary weight, so the edited policy runs exactly as the base policy did, with no guidance at sampling time, no extra forward pass, and no change to the sampler.

\section{Experiments}\label{sec:experiments}

\subsection{Setup}\label{sec:exp_setup}
\paragraph{Implementation details.}
We apply our method to two flow-matching VLAs, QwenGR00T and $\pi_{0.5}$~\citep{intelligence2025pi05}.
QwenGR00T uses Qwen3-VL 2B~\citep{bai2025qwen3vl} as the vision-language backbone with a flow-matching diffusion transformer (DiT) action module~\citep{bjorck2025gr00t}, and $\pi_{0.5}$ uses PaliGemma with an action expert.
Both are initialized from public checkpoints pretrained on the LIBERO demonstrations~\citep{liu2023libero}.
We edit only the key and value projections of the DiT cross-attention for QwenGR00T (25.2M parameters, 1.1\% of the model) and the output projection of each action-expert attention layer for $\pi_{0.5}$ (37.7M parameters, 0.9\% of the model).
We set $\beta = -0.1$, the gate shape $\kappa = 1$, and $\eps_0 = 0.80$ for both models, with $\eta = 1.1$ for QwenGR00T and $\eta = 1.25$ for $\pi_{0.5}$.
Both models are edited for 2,000 steps on a single NVIDIA H200 GPU with AdamW ($\beta_1 = 0.9$, $\beta_2 = 0.95$, gradient clipping at 1.0), a 100-step linear warmup, and a cosine decay from $10^{-4}$ to $10^{-6}$, with batch size 64 for QwenGR00T and 24 for $\pi_{0.5}$.
At inference, QwenGR00T integrates 4 Euler steps into an 8-action chunk, and $\pi_{0.5}$ integrates 10 steps into a 10-action chunk and replans after 5, as in their original configurations.

\paragraph{Data, benchmarks, and metrics.}
We evaluate on SafeLIBERO~\citep{hu2026vlsa}, which places obstacles near the manipulated objects of LIBERO tasks at increasing levels of difficulty, and use its Level~I.
Our $\gD_{\mathrm{edit}}$ consists of 669 demonstrations that complete the goal, object, and spatial tasks without collision, collected by rolling out QwenGR00T and $\pi_{0.5}$ under AEGIS~\citep{hu2026vlsa} and used to edit both models.
$\gD_{\mathrm{retain}}$ is the original LIBERO (spatial, object, goal, and long), the training distribution of the base policies.

Under their standard per-episode settings, we evaluate the goal, object, and spatial suites of SafeLIBERO and measure retention (Retain) on the four LIBERO suites, each with 50 episodes per task as in OpenVLA~\citep{kim2024openvla}.
We report the success rate (SR), the collision-free rate (Safe), the rate of episodes that both succeed and avoid collision (S$\wedge$S), and H, the harmonic mean of Retain and S$\wedge$S, which measures the edit and retention together.

\paragraph{Baselines.}
We compare with COAST~\citep{miao2026coast}, which steers the frozen policy's hidden states at inference time; AEGIS~\citep{hu2026vlsa}, which filters the policy's actions at run time through its CBF-based safety layer; supervised fine-tuning (SFT) of the same layers on the same demonstrations as our method; and ConSFT~\citep{zhang2026consft}, which builds on SFT and down-weights samples of high loss to limit forgetting.
RETAIN~\citep{yadav2026retain} interpolates SFT weights toward the base weights with coefficient $0.9$.
Replay~\citep{rebuffi2017icarl} augments SFT with the standard flow-matching loss on $\gD_{\mathrm{retain}}$ batches.
Distillation~\citep{li2017learning} instead penalizes the squared velocity difference from the frozen base policy on $\gD_{\mathrm{retain}}$ batches.
Only Replay and Distillation train directly on $\gD_{\mathrm{retain}}$ samples.
Our method uses only edited-layer input features on $\gD_{\mathrm{retain}}$ to build the retain subspace, while SFT, ConSFT, and RETAIN do not use $\gD_{\mathrm{retain}}$.

\subsection{Quantitative Evaluation}\label{sec:quant}
The base policies collide in most episodes (Table~\ref{tab:main}). COAST leaves S$\wedge$S near the base level, and AEGIS raises it to 20.6 on QwenGR00T and 45.8 on $\pi_{0.5}$ by filtering every action at run time.
Fine-tuning corrects the behavior at a cost to the original tasks: SFT and ConSFT reach an S$\wedge$S of 47--48 on QwenGR00T and about 43 on $\pi_{0.5}$, but lose about 20 and 6--8 points of Retain, and RETAIN recovers part of this Retain at a lower S$\wedge$S.
Our method reaches a comparable S$\wedge$S on QwenGR00T (46.3) and the highest S$\wedge$S of the fine-tuned methods on $\pi_{0.5}$ (45.2), while keeping Retain 10.4 and 5.7 points above SFT.
This S$\wedge$S rests on avoiding collisions rather than completing more tasks: among the fine-tuned methods, ours attains the highest Safe on both models but a lower SR than SFT and ConSFT.
On $\pi_{0.5}$, it comes within 0.6 points of the S$\wedge$S of AEGIS (45.2 against 45.8), whose rollouts form $\gD_{\mathrm{edit}}$, without its obstacle identification or safety layer at deployment.
Replay and distillation, which add a loss on $\gD_{\mathrm{retain}}$ at every step, keep Retain within 6 points of Base on both models, above ours, but correct the behavior less, with an S$\wedge$S of 38.0 and 39.5 on $\pi_{0.5}$.
Overall, our method attains the highest H of the fine-tuning methods on $\pi_{0.5}$ (61.2, 1.0 point below AEGIS) and the second-highest on QwenGR00T (60.0, after replay's 61.2).

\subsection{Analysis}\label{sec:analysis}

We analyze the components of our method with QwenGR00T on SafeLIBERO, changing one factor at a time from the main setting (Table~\ref{tab:analysis}).

\begin{table}[!tb]
\definecolor{bestcol}{HTML}{C0392B}
\definecolor{secondcol}{HTML}{1F618D}
\providecommand{\best}[1]{\textcolor{bestcol}{\textbf{#1}}}
\providecommand{\second}[1]{\textcolor{secondcol}{\textbf{#1}}}
\caption{\textbf{Analysis on SafeLIBERO with QwenGR00T.}
  Each group varies one factor from the main setting (shaded, $\eta = 1.1$, $\beta = -0.1$, $\kappa = 1$): (a) the guidance strength $\eta$, (b) the swing $\beta$, where $\beta = 0$ is a fixed $\eps$, and (c) the gate, a linear map of the discrepancy or its percentile shaped by $\kappa$.
  \textcolor{bestcol}{\textbf{Best}} and \textcolor{secondcol}{\textbf{second best}} within each group are in bold.}
\label{tab:analysis}
\centering
\footnotesize
\setlength{\tabcolsep}{3.5pt}
\begin{tabular}{lccccc}
\toprule
 & \bf SR\,$\uparrow$ & \bf Safe\,$\uparrow$ & \bf S$\wedge$S\,$\uparrow$ & \bf Retain\,$\uparrow$ & \bf H\,$\uparrow$ \\
\midrule
\multicolumn{6}{l}{(\textbf{a}) Guidance strength $\eta$}\\
\midrule
1.0 & \second{61.2} & 48.7 & 41.7 & \best{88.0} & 56.5 \\
\rowcolor{hshade}
1.1 & \best{63.8} & 57.3 & \best{46.3} & \second{85.3} & \best{60.0} \\
1.25 & 58.2 & 62.7 & \second{44.0} & 81.5 & \second{57.1} \\
1.5 & 41.0 & \second{73.7} & 34.8 & 73.8 & 47.3 \\
2.0 & 17.7 & \best{79.2} & 15.3 & 59.9 & 24.4 \\
\midrule
\multicolumn{6}{l}{(\textbf{b}) Swing $\beta$}\\
\midrule
$+0.1$ & 62.8 & \second{58.2} & 44.2 & 76.0 & 55.9 \\
$0$ & 62.5 & \best{60.2} & \second{46.0} & 80.6 & \second{58.6} \\
$-0.05$ & \second{64.7} & 55.0 & 44.5 & 84.2 & 58.2 \\
\rowcolor{hshade}
$-0.1$ & 63.8 & 57.3 & \best{46.3} & 85.3 & \best{60.0} \\
$-0.2$ & \best{65.5} & 51.5 & 43.7 & \second{87.2} & 58.2 \\
$-0.3$ & 61.8 & 50.0 & 43.5 & \best{87.7} & 58.1 \\
\midrule
\multicolumn{6}{l}{(\textbf{c}) Locality gate shape}\\
\midrule
linear & 63.0 & \second{55.0} & \second{44.3} & 84.1 & \second{58.0} \\
percentile, $\kappa = 0.5$ & \best{64.7} & 53.2 & 42.3 & \best{85.9} & 56.7 \\
\rowcolor{hshade}
percentile, $\kappa = 1$ & \second{63.8} & \best{57.3} & \best{46.3} & \second{85.3} & \best{60.0} \\
percentile, $\kappa = 2$ & 60.8 & 54.2 & 42.0 & 83.5 & 55.9 \\
\bottomrule
\end{tabular}
\end{table}

\paragraph{Guidance strength.}
Increasing $\eta$ in \eqref{eq:cfg} from $1$ to $2$ (Table~\ref{tab:analysis}(a)) raises Safe steadily from 48.7 to 79.2, but SR peaks at $\eta = 1.1$ and drops to 17.7 at $\eta = 2$, as strong extrapolation drives the velocity field away from the demonstrations so the robot avoids obstacles without completing the task.
Retain also falls with $\eta$, as a larger extrapolation asks for a larger correction, so S$\wedge$S and H peak at a moderate $\eta = 1.1$.

\paragraph{Swing direction and range.}
As $\beta$ in \eqref{eq:gate} goes from $+0.1$ to $-0.3$ (Table~\ref{tab:analysis}(b)), Retain rises steadily from 76.0 to 87.7: $\beta = +0.1$ falls near SFT (74.9), whereas $\beta = -0.1$ gains 4.7 points over a fixed $\eps$ ($\beta = 0$) at comparable S$\wedge$S for the highest H, before tighter $\beta$ reduces Safe and S$\wedge$S.
We attribute the gain to which frames update which directions: with a tighter constraint, high-discrepancy frames update only the directions the retained features use least, leaving the remaining directions to low-discrepancy frames whose targets stay close to the base policy.
This agrees with ConSFT~\citep{zhang2026consft} that high-loss samples drive forgetting, except that ConSFT shrinks their update whereas our gate keeps their full target and restricts its directions.

\paragraph{Locality gate shape.}
Table~\ref{tab:analysis}(c) compares the percentile gate across $\kappa$ against a linear discrepancy map (clipped at the 1st and 99th percentiles and rescaled to $[0, 1]$).
The discrepancy is right-skewed over $\gD_{\mathrm{edit}}$, so the linear map gives most frames a small weight and lowers the mean of $\eps_i$ below $\eps_0$, protecting frames less on average (H 58.0), whereas the percentile keeps the mean at $\eps_0$ by construction regardless of discrepancy scale.
Among percentile shapes, $\kappa = 1$ attains the highest H, whereas $\kappa = 0.5$ pushes frames to the extremes and loses Safe, and $\kappa = 2$ concentrates them near $\eps_0$.

\paragraph{Ablation study.}
\begin{table}[!tb]
\definecolor{bestcol}{HTML}{C0392B}
\definecolor{secondcol}{HTML}{1F618D}
\providecommand{\best}[1]{\textcolor{bestcol}{\textbf{#1}}}
\providecommand{\second}[1]{\textcolor{secondcol}{\textbf{#1}}}
\caption{\textbf{Ablation on SafeLIBERO with QwenGR00T.}
Each row below SFT adds one component: extrapolation with $\eta = 1.1$, the projection with a fixed $\eps$, and locality gating (Ours). SFT + fixed projection adds only the projection.
\textcolor{bestcol}{\textbf{Best}} and \textcolor{secondcol}{\textbf{second best}} are in bold, excluding Base.}
\label{tab:ablation}
\begin{center}
\footnotesize\setlength{\tabcolsep}{3pt}%
\fitcolumn{%
\begin{tabular}{lccccc}
\toprule
\bf Method & \bf SR\,$\uparrow$ & \bf Safe\,$\uparrow$ & \bf S$\wedge$S\,$\uparrow$ & \bf Retain\,$\uparrow$ & \cellcolor{hshade}\bf H\,$\uparrow$ \\
\midrule
Base & 25.3 & 6.2 & 4.2 & 95.2 & \cellcolor{hshade}8.0 \\
SFT & \second{65.3} & 55.5 & \second{47.2} & 74.9 & \cellcolor{hshade}57.9 \\
SFT + fixed projection ($\eta = 1$) & \best{66.7} & 51.3 & 45.2 & \best{85.5} & \cellcolor{hshade}\second{59.1} \\
\ours{} w/o projection & 63.0 & \best{63.8} & \best{47.8} & 68.1 & \cellcolor{hshade}56.2 \\
\ours{} w/o locality gating & 62.5 & \second{60.2} & 46.0 & 80.6 & \cellcolor{hshade}58.6 \\
\ours{}                     & 63.8 & 57.3 & 46.3 & \second{85.3} & \cellcolor{hshade}\best{60.0} \\
\bottomrule
\end{tabular}}
\end{center}
\end{table}

In Table~\ref{tab:ablation}, extrapolating the target with $\eta = 1.1$ raises Safe by 8.3 points but costs another 6.8 points of Retain.
The retain-subspace projection with a fixed $\eps = 0.8$ raises Retain by 12.5 points; locality gating at the same mean $\eps$ adds 4.7 more.
Adding the same fixed projection to SFT directly ($\eta = 1$) raises Retain by 10.6 points to 85.5 at a 2.0-point lower S$\wedge$S, close to the full method.
The projection and the gate thus each add retention while S$\wedge$S stays within 1.8 points, and together they raise H from 57.9 for SFT to 60.0, the highest of all variants.

\section{Conclusion}
We studied localized behavior correction for flow-matching VLA policies, where a deployed policy must acquire a demonstrated change in behavior while preserving the competence that the change does not concern. Our framework learns the correction through a guided velocity target and preserves original competence by projecting updates away from a retain subspace, with stronger protection on frames demanding larger corrections. Experiments with two flow-matching VLAs on SafeLIBERO show that our method corrects behavior nearly as well as SFT while retaining substantially more of the original competence, yielding a stronger edit--retention trade-off than SFT and ConSFT on both models.
\FloatBarrier
\subsection*{Limitations and Future Work}
Our method edits a few layers of the action module with the vision-language backbone frozen, so it cannot learn a correction that the frozen features do not distinguish, such as following new instructions.
The projection is exact only for the directions that every frame protects, and building the retain subspace requires edited-layer input features on $\gD_{\mathrm{retain}}$, though only once, before editing.
Finally, we evaluate two models on one simulated benchmark.
Future work will report all comparisons over several seeds with their spread, evaluate held-out settings without correction demonstrations (SafeLIBERO long and Level~II, and unseen initial states), extend to more benchmarks, and validate on a physical robot.

\bibliographystyle{plainnat}
\bibliography{reference}          %

\end{document}